\documentclass[letterpaper]{article}
\usepackage[preprint]{aaai2027}
\usepackage[hyphens]{url}
\usepackage{graphicx}
\usepackage{natbib}
\usepackage{caption}
\usepackage{booktabs}
\usepackage{amsmath,amssymb}
\usepackage{tikz}
\usepackage{nicematrix}
\definecolor{scoreyellow}{HTML}{D8AE14}
\ExplSyntaxOn
\NewDocumentCommand \paintscorecell { m m m }
  {
    \tikz \fill [scoreyellow, fill~opacity=#3]
      (#1-|#2) rectangle (\int_eval:n {#1+1}-|\int_eval:n {#2+1});
  }
\NewDocumentCommand \scorefill { m }
  {
    \tl_gput_right:Nx \g_nicematrix_code_before_tl
      { \exp_not:N \paintscorecell {\arabic{iRow}}{\arabic{jCol}}{#1} }
  }
\ExplSyntaxOff
\newcommand{\bestscore}[1]{\scorefill{.24}\textbf{#1}}
\newcommand{\secondscore}[1]{\scorefill{.10}#1}
\title{DreamPulse: Multi-Rate RGB-Event Sensing for World Action Models}
\author{
  Yinan Zhu\textsuperscript{1,*}, Jianjie Fang\textsuperscript{1,*},
  Lizhi Sun\textsuperscript{1,*}, Ziyou Wang\textsuperscript{1},\\
  Jiacheng Xu\textsuperscript{2}, Haoyang Wang\textsuperscript{1},
  Chen Gao\textsuperscript{1,\textdagger}, Xinlei Chen\textsuperscript{1,\textdagger}
}
\affiliations{
  \textsuperscript{1}Tsinghua University\\
  \textsuperscript{2}Shandong University\\
  \textsuperscript{*}These authors contributed equally and share first authorship.\qquad
  \textsuperscript{\textdagger}Corresponding authors.
}
\begin{document}
\maketitle
\begin{abstract}
Event sensing encodes local brightness changes with fine temporal structure, complementing the appearance and semantic context of RGB images.
Yet exploiting this complementary signal for robot manipulation without requiring an event camera at deployment remains challenging.
We introduce \textbf{DreamPulse}, a slow--fast event-residual world action model that learns multi-rate dynamics from RGB keyframes and event supervision while retaining RGB-only visual input at inference.
A 1.77M-parameter event encoder--decoder compresses polarity-separated temporal windows into intermediate dynamics targets, replacing dense intermediate RGB prediction while preserving the action sampling rate.
In the \emph{Event Residual Dynamics} module, a shared causal diffusion transformer jointly models event residuals, actions, and a terminal RGB state.
During training, EventBridge aligns a summary of each chunk's predicted residuals with the difference between its final and initial RGB features.
At deployment, PulseRollout jointly denoises event and action latents without rendering future images.
Compared with DreamZero on H20 GPUs, DreamPulse reduces the time per early training update by 81\% and latency per 24-action chunk by 64\%.
On LIBERO-Plus, DreamPulse achieves 84.6\% success under lighting changes and 79.6\% overall. Under normal lighting, DreamPulse completes the physical pick-and-place task in all 20 trials.
\end{abstract}
\begin{figure*}[t]
  \centering
  \includegraphics[width=\textwidth]{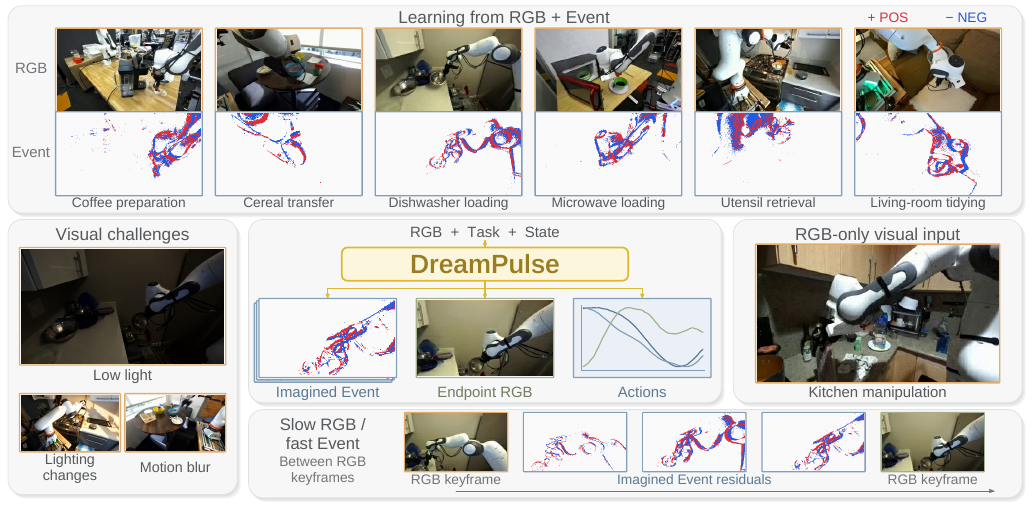}
  \caption{DreamPulse learns complementary RGB scene context and event dynamics for manipulation under changing illumination and motion blur. Intermediate event residuals connect RGB keyframes to action prediction; deployment uses RGB visual observations alone. Red/blue denote positive/negative events. Scenes and challenges are conceptual illustrations.}
  \label{fig:overview}
\end{figure*}
\section{Introduction}
\label{sec:intro}

Robotic manipulation requires semantic scene context and sensitivity to rapid changes, yet low light and motion blur degrade the RGB observations used for control.
Vision-language-action (VLA) models transfer pretrained knowledge to actions~\cite{openvla,pi05}; world action models (WAMs) additionally learn predicted visual consequences~\cite{uwm,dreamzero}.
Representing those consequences as dense intermediate video repeatedly models persistent appearance alongside interaction dynamics.
Each additional visual token adds computation during training and at every denoising step.

Event cameras record asynchronous, signed brightness changes, complementing RGB appearance with fine temporal structure~\cite{gallego}.
E-VLA and Event-VLA exploit measured events for manipulation under degraded illumination~\cite{evla,eventvla}; ECHO combines event foresight with visual-transition supervision~\cite{echo}.
These approaches retain event observations during deployment.
We investigate whether event supervision can instead shape an internally generated dynamics representation for a policy whose visual input remains RGB.

We introduce \textbf{DreamPulse}, a slow--fast event-residual world action model that couples RGB keyframes with compact event dynamics (Fig.~\ref{fig:overview}).
Following unified world--action prediction~\cite{uwm}, a shared transformer generates intermediate event residuals, action chunks, and a terminal RGB state.
Events replace intermediate video targets while actions retain their original sampling rate.
A lightweight codec compresses event windows. Our \emph{Event Residual Dynamics} module uses EventBridge to align their cumulative effect with RGB feature changes and PulseRollout to jointly denoise event and action latents.
For each 24-action chunk, 192 event tokens represent the intervening motion during training and inference. The policy can therefore predict actions without reconstructing intermediate images.
We evaluate sensitivity to lighting and six other perturbations in LIBERO-Plus and measure pick-and-place success on a physical robot under normal lighting.
\section{Related Work}
\label{sec:related}

\noindent\textbf{Robust and efficient vision-language-action models.}
OpenVLA transfers pretrained visual and language representations to policies learned from robot demonstrations~\cite{openvla}.
RobustVLA addresses disturbances on both sides of the policy by training against worst-case action perturbations and encouraging consistent predictions under input corruption~\cite{robustvla}.
In that study, robustness to visual corruption did not reliably transfer to disturbances in other modalities. A controlled comparison likewise found that reinforcement learning improved recovery from execution errors over supervised fine-tuning, while the two approaches showed comparable robustness to visual shifts~\cite{rlvla}.
Other work reduces the cost of generating and executing actions. FAST tokenizes action sequences in the frequency domain~\cite{fast}. OpenVLA-OFT combines parallel decoding with chunked, continuous action regression~\cite{oft}. Real-time chunking starts generating the next chunk while the current one is executing and maintains continuity at the boundary~\cite{rtc}.
DreamPulse predicts event residuals at a fixed action sampling rate.

\noindent\textbf{World action models.}
Predicting how a scene will change gives a policy a training signal for the consequences of an action. UWM couples video and action diffusion in one transformer and reports improved robustness to visual distractors~\cite{uwm}. VideoVLA adapts a pretrained video generator to forecast both an action sequence and its visual outcome~\cite{videovla}.
Video Prediction Policy conditions control on predictive visual features~\cite{vpp}. Dyn-VPP further aligns those features with the visual dynamics of expert demonstrations during post-training~\cite{dynvpp}.
CAER compares predictions with and without the action input to give action-sensitive video regions greater weight in the training loss~\cite{fang2026caer}.
DreamZero couples video and action generation with fewer denoising steps, cached features, and asynchronous execution to reduce latency~\cite{dreamzero}.
DreamPulse retains an RGB endpoint and represents the intervening motion with event residuals. The computational comparison with DreamZero uses the same action horizon so that a shorter command sequence cannot account for the difference in cost.

\noindent\textbf{Event-based dynamics and robot control.}
Combining frame appearance with asynchronous events supports low-latency detection~\cite{dagr}. State-space models aggregate events over time and accommodate changes in the frequency at which predictions are requested~\cite{ssm}.
Fast Feature Field (F$^3$) learns features for robot perception by predicting future events~\cite{f3}. UniDynamics uses event and RGB observations to predict future appearance, depth, and optical flow~\cite{unidynamics}.
For manipulation, E-VLA uses measured events in dark and motion-blurred scenes~\cite{evla}, and Event-VLA conditions event fusion on the action to handle illumination changes~\cite{eventvla}.
ECHO uses wrist events to explain changes in RGB features, retain a history of gripper motion, and anticipate a future event window~\cite{echo}.
These policies consume event observations during execution. In DreamPulse, EventBridge uses an RGB endpoint change to supervise the event representation. PulseRollout generates the intervening event latents jointly with actions from the RGB observations available to the robot.
\begin{figure*}[t]
  \centering
  \includegraphics[width=\textwidth]{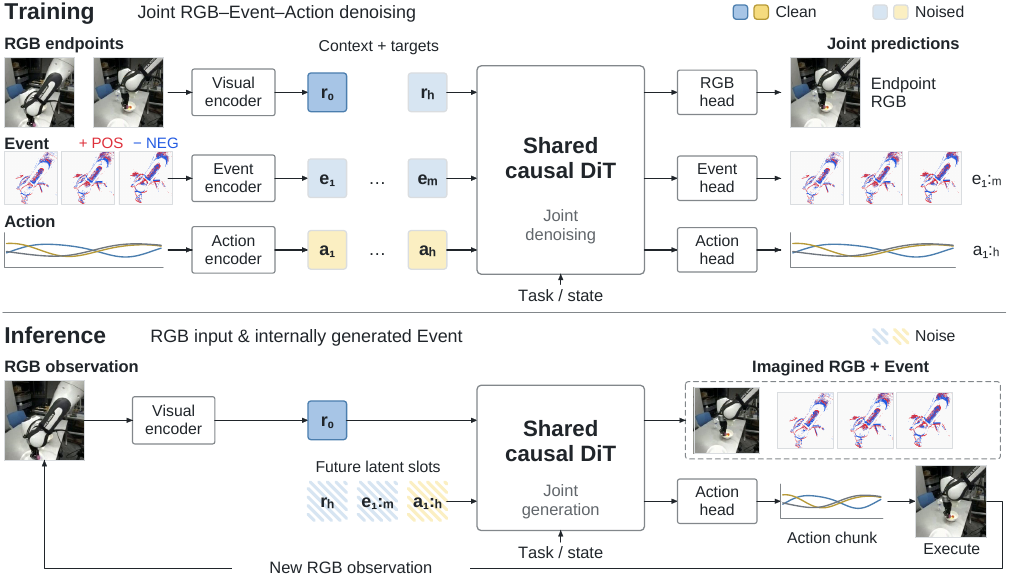}
  \caption{Event Residual Dynamics. With codecs frozen during training (top), EventBridge aligns a readout of predicted events $e_{1:m}$ with the RGB feature change from $r_0$ to $r_h$. At inference (bottom), PulseRollout jointly denoises event and action latents given RGB, task, and state. The robot executes $a_{1:h}$ and updates its RGB view.}
  \label{fig:architecture}
\end{figure*}
\section{Method}
\label{sec:method}

At time $t$, DreamPulse observes RGB history, robot state $q_t$, and a task instruction $c$. Over a horizon $\Delta$, it predicts a sequence of actions $A_t$, the intervening event activity $E_t$, and an RGB endpoint $I_{t+\Delta}$ (Fig.~\ref{fig:architecture}). The endpoints describe what the scene looks like before and after a chunk. The event sequence describes where and when brightness changes within it. Actions retain their original sampling rate.

\subsection{Multi-Rate Event Representation}
\label{sec:event_representation}

An event $e_i=(x_i,y_i,\tau_i,p_i)$ records the time, position, and polarity $p_i\in\{-1,+1\}$ of a threshold crossing in log intensity~\cite{gallego}. Let $L=\log(J+\epsilon)$ for intensity $J$ and a small positive $\epsilon$. At an ideal pixel with symmetric contrast threshold $\kappa$, the relationship between the signed count and the net change in log intensity is
\begin{equation}
 L(x,y,t+\Delta)-L(x,y,t)
 \ \approx\ \kappa\!\!\sum_{\substack{i:\,(x_i,y_i)=(x,y)\\t\leq\tau_i<t+\Delta}}\!p_i.
 \label{eq:event_residual}
\end{equation}
Two endpoints can have similar intensities even when an edge crosses a pixel and moves back. Taking a single signed sum would cancel that pair of changes. We therefore divide the interval into ordered windows $B_j=[t+j\delta,t+(j+1)\delta)$ and form a count map for each polarity,
\begin{equation}
 C_{j,p}(x,y)=\sum_{\substack{i:\tau_i\in B_j,\ p_i=p}}
 \mathbf{1}\{(x_i,y_i)=(x,y)\}.
 \label{eq:event_counts}
\end{equation}
The codec uses $\delta=1/15$\,s. At this resolution the target preserves the order of windows and the strength of each polarity within a window. Absolute appearance comes from the RGB keyframes.

Equation~\eqref{eq:event_residual} also identifies which lighting changes this representation can absorb. For positive intensities well above $\epsilon$, a constant multiplicative gain contributes the same offset to both log intensities. A gain that changes during the interval contributes its own brightness difference. An event at a gripper edge can therefore reflect either relative motion or a moving shadow. RGB supplies the object identity and spatial context needed to interpret that change.

\subsection{Constructing Event Supervision}
\label{sec:event_data}

We align RGB, state, and actions within each demonstration and split by trajectory so all its windows stay in one partition. For RGB demonstrations, V2CE uses a 3D U-Net to predict ten temporal bins per polarity between successive frames~\cite{v2ce}. Local dynamics-aware timestamp inference (LDATI) assigns times within each frame interval. We accumulate the events with Eq.~\eqref{eq:event_counts}, retaining silent windows. These inferred timestamps are limited by the information in the source frames.

The codec pretraining set contains 2,463 episodes. We assemble a $320\times640$ RGB canvas with a wrist view in the upper half and two exterior views below it. V2CE processes the composite in segments of 16 frame pairs. We check timestamps against the recording duration, coordinates against the image bounds, and the polarity of each event before accumulation. In the physical adaptation data we convert the front and wrist views separately and then assemble their event maps. Both conversion paths deliver the same two polarities and ordered windows.

We selected the offline converter using a RoboTwin clip ($320\times240$) and a physical cloth-folding clip ($640\times480$), each with 120 frames at 30\,fps (Table~\ref{tab:event_conversion}). Threshold differencing converts inter-frame changes in log intensity directly. The v2e simulator includes interpolation and configurable sensor noise~\cite{v2e}, and DVS-Voltmeter models the stochastic evolution of pixel voltage~\cite{dvsvoltmeter}. On these clips, V2CE preserved moving contours with less visible background activity than the tested noisy simulators. This qualitative choice concerns the supervision supplied to the codec. The available clips provide RGB observations only.

\subsection{Lightweight Event Encoder--Decoder}
\label{sec:event_codec}
\begin{figure}[t]
  \centering
  \includegraphics[width=\columnwidth]{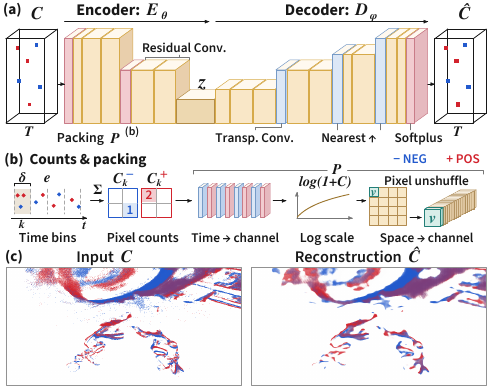}
  \caption{Lightweight event codec. Four polarity-separated windows are packed into channels, transformed by $\log(1+C)$, and spatially rearranged before residual encoding. Decoding reconstructs nonnegative counts. The held-out example uses a shared color scale for input and reconstruction.}
  \label{fig:event_codec}
\end{figure}

The deterministic codec in Fig.~\ref{fig:event_codec} has 1.77M parameters. It follows the multiscale residual encoder--decoder design of video codecs~\cite{wan}. Four consecutive windows are packed into eight time-polarity channels and transformed by $\log(1+C)$. PixelUnshuffle moves each $4\times4$ neighborhood into channels, retaining its samples. A 64-channel convolution and two residual blocks process this grid. A stride-five convolution, two 96-channel residual blocks, and a $1\times1$ projection produce 16 latent channels on a $16\times32$ grid. Each residual block adds $0.2W_2\operatorname{SiLU}(W_1h)$ to its input $h$ using $3\times3$ convolutions. The decoder uses a stride-five transposed convolution and two nearest-neighbor $2\times$ upsampling stages with convolutions. Softplus produces nonnegative counts.

For a pretraining canvas, the eight input channels contain $8\times320\times640$ scalars. The latent contains $16\times16\times32$, a $200\times$ reduction. A $4\times4$ spatial patch of the latent supplies 256 scalars to one token projection. The grid yields 32 tokens per group, hence 192 event tokens for a 24-window chunk and 768 for 96 windows. Compression comes from this change in tensor dimensions. The convolutions still operate on dense grids.

Validity is defined at the same temporal resolution as the encoder. Let $M_j$ indicate that window $j$ lies inside the recorded trajectory. The four windows of group $k$ enter the encoder together, so its mask in the event flow loss is
\begin{equation}
 M^E_k=\prod_{r=0}^{3}M_{4k+r}.
 \label{eq:event_mask}
\end{equation}
A complete group with zero events contributes a valid zero-count target. A group extending past the end of a demonstration has $M^E_k=0$, even if it contains some observed windows. This prevents the codec's joint access within a group from turning padded intervals into training targets.

\noindent\textbf{Reconstruction training.}
For predicted counts $\widehat C$, the reconstruction objective is
\begin{equation}
\begin{split}
 \mathcal L_{\mathrm{AE}}={}&\mathcal L_{\mathrm{cnt}}+\mathcal L_{\mathrm{bal}}
 +0.2(\mathcal L_{\mathrm{str}}+\mathcal L_{\mathrm{geo}}+\mathcal L_{\mathrm{sup}})\\
 &+0.15\mathcal L_{\mathrm{pol}}+0.25\mathcal L_{\mathrm{phase}}
 +0.1\mathcal L_{\mathrm{mass}}.
\end{split}
\label{eq:codec_loss}
\end{equation}
The count term combines log-count error, occupancy, temporal differences, pooled counts, and relative error. Temporal differences penalize a reconstructed edge that appears in the wrong window even if its total count over the group is correct. The balance term gives sparse regions more weight. The structure, geometry, and support terms preserve local contours and their occupied area across scales. The final three terms penalize polarity errors, stride-related periodic artifacts, and errors in total event count. These terms train the codec before it is used to supervise action learning.

We pretrain the codec from random initialization for 40,000 AdamW updates on 24-window samples. The peak learning rate is $10^{-4}$, weight decay is $10^{-5}$, warmup lasts 100 updates, and the gradient norm is clipped at 5. Counts and losses use FP32 during BF16 training. With probability 0.1 we apply the same rectangular mask to input and target, retaining approximately 95\% of the canvas without rescaling it.

\subsection{Event Residual Dynamics}
\label{sec:joint}

Frozen RGB and event codecs encode the visual targets. Given context $\mathcal H$ consisting of the RGB history, task, and robot state, the causal diffusion transformer (DiT) models $Y=(Z^E,A,Z^R_{\mathrm{end}})$. Here $Z^E$ contains the ordered event latents, $A$ is the action chunk, and $Z^R_{\mathrm{end}}$ encodes the terminal RGB frame. Current visual observations remain clean. All future targets presented to the velocity predictor are noised. For Gaussian noise $\varepsilon$ and flow time $s\in[0,1]$, joint flow matching~\cite{flowmatching} uses
\begin{equation}
\begin{split}
 Y_s&=(1-s)\varepsilon+sY,\qquad U=Y-\varepsilon,\\
 \mathcal L_{\mathrm{FM}}&=\mathbb E\sum_{m\in\{E,A,R\}}\lambda_m
 \left\|v^m_\theta(Y_s,\mathcal H,s)-U^m\right\|_{\mathrm{mean}}^2 .
\end{split}
\label{eq:joint_flow}
\end{equation}
The squared error is averaged over the valid elements of each modality before applying $\lambda_m$. The larger number of visual elements therefore does not by itself give vision more weight than action.

\noindent\textbf{EventBridge.}
Different event sequences can connect the same RGB endpoints. EventBridge learns a readout $B_\theta$ of the predicted clean event latents $\widehat Z^E$ over the chunk. The frozen visual encoder $\Phi$ supplies the observed endpoint change for the alignment loss
\begin{equation}
 \mathcal L_{\mathrm B}=\ell_{\mathrm{align}}\!\left(
 B_\theta(\widehat Z^E),\operatorname{sg}[\Phi(I_{t+\Delta})-\Phi(I_t)]\right).
 \label{eq:eventbridge}
\end{equation}
The stop-gradient operator $\operatorname{sg}$ fixes the observed transition as the target. The event flow loss still supervises the sequence of intermediate groups. The feature-space loss supplies endpoint information that a local count reconstruction alone cannot specify.

\noindent\textbf{PulseRollout.}
Event and action latents interact at each denoising step. The causal mask keeps future observed chunks out of the context, and the four-window event groups remain indivisible prediction targets. In a rollout, PulseRollout initializes the event and action slots from noise and advances both along the same flow schedule. Each step calls the shared transformer once for both streams. This makes an evolving estimate of the intermediate motion available to the action head without decoding a sequence of images.

For a rollout with endpoint generation disabled, write $X_s=(Z_s^E,A_s)$. The paired update integrates
\begin{equation}
 \frac{\mathrm dX_s}{\mathrm ds}
   = (v_\theta^E,v_\theta^A)(X_s,\mathcal H,s), \qquad 0\leq s\leq1 .
 \label{eq:pulse_rollout}
\end{equation}
Flow time $s$ indexes refinements of the whole chunk. Physical time indexes the commands inside it. RGB stays fixed during denoising. After execution, the next measured image anchors the next prediction.

\subsection{Training and RGB-Only Deployment}
\label{sec:deployment}

World--action training freezes both codecs and trains the DiT and action head on aligned trajectories. The full design combines $\mathcal L_{\mathrm{FM}}+\lambda_{\mathrm B}\mathcal L_{\mathrm B}$. The terminal RGB latent supplies an auxiliary training target. At deployment, the latest RGB measurement refreshes the visual context for each chunk~\cite{dreamzero}. The policy executes the resulting actions at their original rate. Event latents stay internal unless a decoded visualization is requested.

\noindent\textbf{Robot adaptation.}
The physical pick-and-place dataset has 46 demonstrations, split by episode into 38 for training, four for validation, and four for testing. We use the step-20,000 checkpoint with LoRA rank and scaling parameter both set to four. The action, event, and RGB flow losses have weights 1, 1, and 0.25. For this checkpoint the auxiliary loss compares event maps reconstructed through the frozen event codec. Equation~\eqref{eq:eventbridge} gives the feature-space objective of the full design. The physical results in Sec.~\ref{sec:experiments} characterize the reconstruction-trained variant.

\noindent\textbf{Robot interface.}
Two RealSense cameras provide $180\times320$ front and wrist RGB inputs. The client records seven joint angles, gripper closure, and the tool-center-point pose. The instruction is \emph{Pick up the green block and place it in the purple plate.} Each action contains a six-dimensional Cartesian offset in the robot base frame relative to the pose at the start of the chunk, plus a gripper request. Two RTX A6000 GPUs generate the event and action chunk in ten denoising steps, reusing visual features from at most one prior observation. Terminal RGB generation is disabled for this rollout. The client executes 24 commands at 15\,Hz, covering 1.6\,s of commanded motion before the next chunk.
\section{Experiments}
\label{sec:experiments}

We evaluate computational cost, physical pick-and-place success, and robustness to seven simulated perturbations.

\begin{table}[tb]
\centering
{\small
\begin{tabular*}{\columnwidth}{@{\extracolsep{\fill}}lrrr@{}}
\toprule
Workload & DreamZero & DreamPulse & Speedup \\
\midrule
Training update & 19.58 & 3.69 & $5.30\times$ \\
\quad Encoding & 1.37 & 0.11 & $12.49\times$ \\
\quad DiT forward & 4.45 & 1.14 & $3.90\times$ \\
\quad Backward & 13.25 & 1.98 & $6.67\times$ \\
\midrule
Action chunk & 5.86 & 2.10 & $2.79\times$ \\
\quad Conditioning & 0.72 & 0.09 & $8.13\times$ \\
\quad Denoising & 4.85 & 1.99 & $2.44\times$ \\
\bottomrule
\end{tabular*}}
\caption{H20 profile. Mean seconds per training update on eight GPUs or per 24-action request on one GPU. Indented rows give selected components of each total.}
\label{tab:compute_profile}
\end{table}

\begin{table}[tb]
\centering
{\small
\begin{tabular*}{\columnwidth}{@{\extracolsep{\fill}}lr@{}}
\toprule
DreamPulse under normal lighting & Result \\
\midrule
Pick-and-place task success & 20/20 (100\%) \\
Chunk request, median & 2.48\,s \\
Chunk request, 95th percentile & 2.61\,s \\
\bottomrule
\end{tabular*}}
\caption{Physical pick-and-place success over 20 trials. Client round-trip times cover 60 requests for 24-action chunks across eight separate rollouts with the step-20,000 checkpoint on two RTX A6000 GPUs.}
\label{tab:real_results}
\end{table}

\begin{table*}[t]
\centering
{\small
\begin{NiceTabular*}{\textwidth}{@{\extracolsep{\fill}}lrrrrrrrr@{}}
\toprule
Method & Camera & Robot & Language & Light & Backgr. & Noise & Layout & Total \\
\midrule
OpenVLA~\cite{openvla} & 1.1 & 4.1 & 26.8 & 4.4 & 25.3 & 19.3 & 31.6 & 16.1 \\
NORA~\cite{nora} & 4.0 & 41.1 & 67.0 & 31.0 & 50.5 & 17.6 & 63.9 & 39.3 \\
OpenVLA-OFT$_{\mathrm{w}}$~\cite{oft} & 16.8 & 43.7 & 73.2 & 68.2 & \bestscore{92.5} & 51.4 & 72.3 & 59.7 \\
WorldVLA~\cite{worldvla} & 0.3 & 30.2 & 44.2 & 29.4 & 14.5 & 12.2 & 39.4 & 24.3 \\
$\pi_0$-FAST~\cite{fast} & \secondscore{66.4} & 24.8 & 63.3 & 73.0 & 67.7 & \secondscore{75.8} & 70.3 & 63.0 \\
UniVLA~\cite{univla} & 4.3 & 50.3 & 71.8 & 59.1 & 80.0 & 25.3 & 34.3 & 46.4 \\
Motus~\cite{motus,awam} & 17.9 & 43.3 & 74.1 & 54.7 & 44.9 & 26.2 & 52.0 & 44.0 \\
Fast-WAM~\cite{fastwam,awam} & 18.8 & 44.5 & 68.9 & 78.2 & 45.7 & 29.8 & 60.7 & 48.2 \\
LingBot-VA~\cite{lingbotva,reswam} & 40.9 & \bestscore{83.0} & \secondscore{86.4} & 82.3 & 53.1 & 64.4 & \secondscore{76.2} & 69.5 \\
SplineWAM-Window~\cite{splinewam} & 57.0 & \secondscore{73.7} & \bestscore{87.8} & \secondscore{84.2} & 54.7 & 74.3 & \bestscore{79.1} & \secondscore{73.3} \\
\midrule
\textbf{DreamPulse (Ours)} & \bestscore{81.5} & 71.8 & 78.5 & \bestscore{\textit{84.6}} & \secondscore{86.0} & \bestscore{83.3} & 74.0 & \bestscore{79.6} \\
\bottomrule
\end{NiceTabular*}}
\caption{LIBERO-Plus success (\%, $\uparrow$). Baselines 1--6 use diagnostic variants~\cite{liberodiagnostics} and 7--10 the release. Dark and light fills mark the top two per column. Event contrast at moving edges may help explain DreamPulse's 84.6\% on Light.}
\label{tab:benchmark_results}
\end{table*}

\noindent\textbf{Training and inference cost.}
Table~\ref{tab:compute_profile} reports H20 timings. DreamPulse and DreamZero~\cite{dreamzero} use their native visual targets. For the same 96 actions, DreamPulse processes 2,036 tokens per training sample and DreamZero 14,500. We timed ten full-parameter updates after three warm-ups on eight GPUs (global batch eight, BF16 compute, FP32 master weights). Samples were prepared in advance and the auxiliary event-structure loss was inactive. Backpropagation accounts for 11.26 of the 15.89 seconds saved per update.

At inference, both models received identical GPU-resident RGB, state, and language inputs with a fresh cache. Each generated 24 actions in ten denoising steps at unit guidance. We averaged 80 batch-one requests per model (ten per GPU after three warm-ups), timed through action denormalization. The profile used pretrained backbone weights and newly initialized DreamPulse modality layers.

Table~\ref{tab:event_conversion} reports the offline cost of constructing the event targets used during training. The H20 profiles begin after these targets have been prepared.
\begin{table}[tb]
\centering
{\small
\begin{tabular}{@{}lrr@{}}
\toprule
Conversion method & RoboTwin (s) & Cloth (s) \\
\midrule
Threshold ($\kappa=0.2$) & 0.23 & 0.40 \\
v2e-clean & 2.05 & 27.20 \\
v2e-noisy & 9.44 & 62.52 \\
DVS-Voltmeter & 18.75 & 41.30 \\
V2CE + LDATI & 8.48 & 11.93 \\
\bottomrule
\end{tabular}}
\caption{Offline RGB-to-event conversion time for two 120-frame clips at 30\,fps. LDATI denotes local dynamics-aware timestamp inference.}
\label{tab:event_conversion}
\end{table}

\begin{figure}[t]
\centering
\includegraphics[width=\columnwidth]{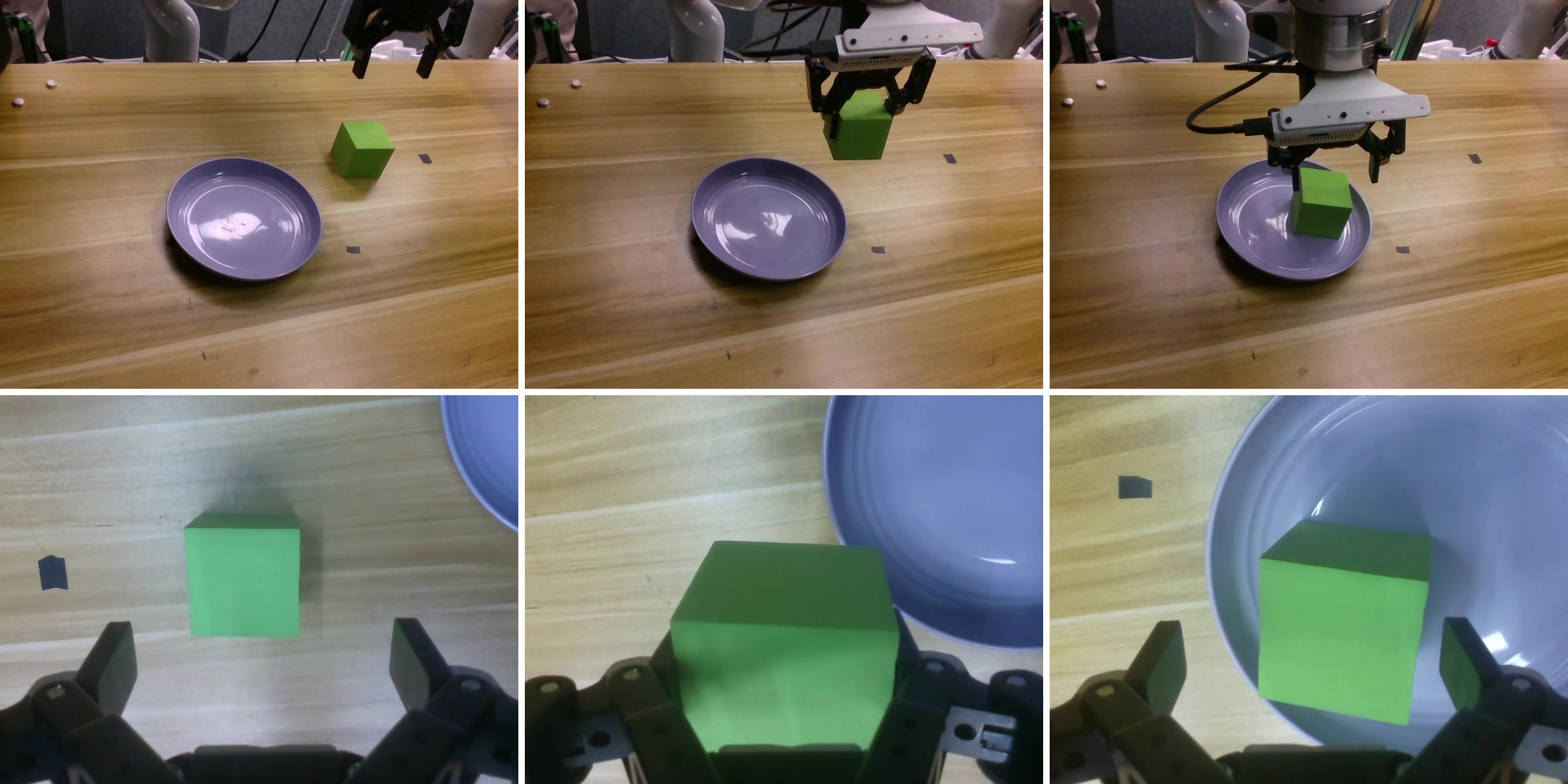}
\caption{Physical pick-and-place under normal lighting. Front (top) and wrist (bottom) views show approach, lift, and release in one rollout. The block rests in the plate at right.}
\label{fig:real_pnp}
\end{figure}

\noindent\textbf{Physical pick-and-place.}
Under normal room lighting, the Franka arm with a Robotiq gripper must pick up the green block and release it into the purple plate. DreamPulse conditions on front and wrist RGB views, robot state, and the instruction. Its robot-specific auxiliary training loss compares decoded event maps. The client executes 24 commands per chunk at 15\,Hz. DreamPulse completed the task in all 20 trials (Table~\ref{tab:real_results}). Figure~\ref{fig:real_pnp} shows transport and release in a separate rollout.

We count a success when the block remains in the plate after release. For 20 successes in 20 trials, the two-sided exact 95\% binomial interval is 83.2--100\%, assuming independent trials with a common success probability. The latency sample comprises 60 returned requests across eight separately recorded rollouts. Timing starts when the client sends an assembled observation and ends when it converts the reply into an action array. Image acquisition and arm motion fall outside this interval. The H20 profile starts with inputs already on the GPU.

\noindent\textbf{LIBERO-Plus evaluation protocol.}
For the first six baselines in Table~\ref{tab:benchmark_results}, \citet[Table~1]{liberodiagnostics} report perturbed success alongside a clean Original column. OpenVLA-OFT$_{\mathrm{w}}$ uses only the external view. Scores on the released benchmark for Motus and Fast-WAM come from \citet[Table~3]{awam}, LingBot-VA from \citet[Table~1]{reswam}, and SplineWAM-Window from \citet[App.~A, Table~3]{splinewam}.

The diagnostic set has 500 variants per suite and category (2,000 per category)~\citep[App.~C]{liberodiagnostics}. Filtering and balancing yields 10,030 released variants~\cite{liberoplus} and changes which tasks each category contains. For $n_c$ trials in category $c$ with success rate $s_c$ (\%), the pooled rate is
\begin{equation}
 S=\frac{\sum_{c=1}^{7}n_c s_c}{\sum_{c=1}^{7}n_c}.
 \label{eq:pooled_success}
\end{equation}
In table order, the release contains 1,599, 1,550, 1,537, 1,142, 1,076, 1,601, and 1,525 variants. DreamPulse category scores (\%) are 81.46, 71.83, 78.49, 84.60, 85.98, 83.27, and 73.98. Weighting these rates by the released variant counts gives 79.51\%. Equal category weights give 79.94\%. We retain the reported overall rate of 79.55\%, displayed as 79.6\%. Reconstructing that rate exactly requires the original per-category success and trial counts.

The Light category pools perturbations in illumination intensity, direction, color, and shadows. The physical pick-and-place trials use normal room lighting.

\noindent\textbf{Generalization to lighting changes.}
After standard LIBERO adaptation, Light (84.6\%) trails only Background (86.0\%) on LIBERO-Plus~\cite{liberoplus}. Noise scores 83.3\% and Robot 71.8\%. Baseline Light scores span 4.4--84.2\% (Table~\ref{tab:benchmark_results}).

Event pixels measure log-intensity changes~\cite{gallego}. A fixed illumination gain cancels, so moving edges retain contrast. Moving shadows can also trigger events. DreamPulse learns these cues from RGB-derived targets. Holding wrist views fixed would separate event supervision from wrist-view grasp cues~\cite{liberodiagnostics}.
\section{Conclusion}
\label{sec:conclusion}

DreamPulse uses compact event residuals for RGB-only control, reducing H20 update and inference time at a fixed action horizon.
Its Light score of 84.6\% is 0.4 points above SplineWAM-Window. All 20 physical pick-and-place trials succeeded under normal lighting.
RGB-derived events depend on the source frames. Future work should test synchronized physical events and calibrate uncertainty under weak visual evidence.
\clearpage
{\small\FloatBarrier
}
\end{document}